\pdfoutput=1
\documentclass{article}

\usepackage{microtype}
\usepackage{graphicx}
\usepackage{booktabs}
\usepackage{hyperref}

\usepackage{ladderstyle}

\usepackage{amsmath}
\usepackage{amssymb}
\usepackage{mathtools}
\usepackage{amsthm}
\usepackage{tikz}
\usetikzlibrary{arrows.meta}

\definecolor{ink}{HTML}{183B56}
\definecolor{teal}{HTML}{006F68}
\definecolor{rust}{HTML}{A3431E}

\theoremstyle{plain}
\newtheorem{theorem}{Theorem}[section]
\newtheorem{proposition}[theorem]{Proposition}

\newtheorem{corollary}[theorem]{Corollary}
\theoremstyle{definition}
\newtheorem{definition}[theorem]{Definition}
\newtheorem{example}[theorem]{Example}

\newcommand{\bs}[1]{\boldsymbol{#1}}
\newcommand{\dataset}{\mathcal D}
\newcommand{\E}{\mathbb E}
\newcommand{\one}{\mathbf 1}
\newcommand{\T}{^{\mathsf T}}
\newcommand{\joint}{\mathrm{L3}_{\mathrm{all}}}
\newcommand{\point}{\mathrm{L3}_{\mathrm{one}}}
\newcommand{\Ifine}{\mathcal I_{\mathrm{fine}}}
\newcommand{\Icoarse}{\mathcal I_{\mathrm{coarse}}}
\newcommand{\Gfine}{G_{\mathrm{fine}}}
\newcommand{\Gcoarse}{G_{\mathrm{coarse}}}
\DeclareMathOperator{\Cov}{Cov}
\DeclareMathOperator{\Var}{Var}
\DeclareMathOperator{\KL}{KL}

\papertitlerunning{The Supervision Ladder for Tabular Foundation Models}

\begin{document}

\twocolumn[
  \papertitle{The Supervision Ladder for Tabular Foundation Models}

  \begin{paperauthorlist}
    \paperauthor{Tobias Maringgele}{tum}
  \end{paperauthorlist}

  \paperaffiliation{tum}{Technical University of Munich, Munich, Germany}
  \papercorrespondingauthor{Tobias Maringgele}{tobias.maringgele@tum.de}

  \paperkeywords{tabular foundation models, prior-data fitted networks, soft labels, gradient variance, posterior predictive distribution}

  \vskip 0.3in
]

\printAffiliationsAndNotice{}

\begin{abstract}
Simulators that generate pretraining tables for tabular foundation models can supervise with probabilities that average over hidden variables, such as latent features or the mechanism that generated the table, instead of hard labels. We organize these targets into a supervision ladder, from the hard label to the posterior predictive distribution, and show how to climb it with few samples by reusing the simulator's own draw. Because training averages gradients over many query rows, a target that is less noisy for every row can still make the averaged gradient noisier. This cannot happen when every row's target keeps the full model input and averages over the same simulator variables, but rowwise posterior predictive targets can raise the variance by up to a factor $(q+1)^2/(4q)$ for $q$ queries. On a discrete prior, richer targets cut the updates needed by up to $5.9\times$ before accounting for their cost. Yet on 1,000-row tables a rowwise target reduced per-query gradient variance by 22\% while raising table-gradient variance by 57--61\%, and gains did not consistently transfer to 38 real datasets.
\end{abstract}

\section{Introduction}\label{sec:intro}
Tabular foundation models (TFMs) are pretrained on millions of tables drawn from a simulator \citep{muller2022pfn,hollmann2023tabpfn,hollmann2025nature}. Each table has a labeled \emph{context} and unlabeled \emph{queries}, and the model learns to predict the query labels. The simulator knows much more than these labels: it knows how each table was generated. Can this knowledge provide better training targets?

\begin{figure*}[t]
\centering
\begin{tikzpicture}[x=1cm,y=1cm,>=Stealth,font=\small,
  rung/.style={draw=ink,rounded corners=2pt,inner sep=3pt,minimum width=3.05cm,
    minimum height=1.12cm,align=center,fill=ink!4},
  arr/.style={->,ink,line width=.8pt},lab/.style={font=\footnotesize,align=center}]
\node[rung] (a) at (0,0) {\textbf{L0}\\Outcome known\\[1pt]\footnotesize$\{V,M,U,\bs Y\}$};
\node[rung] (b) at (4.3,0) {\textbf{L1}\\Traffic known\\[1pt]\footnotesize$\{V,M,U\}$};
\node[rung] (c) at (8.6,0) {\textbf{L2}\\Warehouse known\\[1pt]\footnotesize$\{V,M\}$};
\node[rung,draw=teal,fill=teal!6] (d) at (12.9,0) {$\bs{\joint}$\\All routes\\[1pt]\footnotesize$\{V\}$};
\draw[arr] (a) -- (b);
\draw[arr] (b) -- (c);
\draw[arr] (c) -- (d);
\node[lab,text=ink] at (2.15,1.08) {Average over\\outcomes};
\node[lab,text=ink] at (6.45,1.08) {Average over\\traffic};
\node[lab,text=teal] at (10.75,1.08) {Average over\\warehouses};
\node[rung,draw=rust,fill=rust!5] (e) at (12.9,-1.6) {$\bs{\point}$\\One route\\[1pt]\footnotesize$\{V_i\}$};
\draw[->,rust,densely dashed,thick] (c.south) |- (e.west);
\node[lab,anchor=east,text=rust,align=right] at (8.4,-1.6) {Infer the warehouse from the past deliveries\\and only the route of query $i$};
\end{tikzpicture}
\caption{The supervision ladder in the delivery example. Each box gives what the teacher knows (Definition~\ref{def:ladder}). Solid arrows keep all routes visible to the teacher, so gradient variance cannot increase (Proposition~\ref{prop:projection}). The dashed arrow discards the other queries' routes, which can increase the variance of the averaged gradient even when the model predicts one delivery at a time (Section~\ref{sec:point}).}\label{fig:ladder}
\end{figure*}
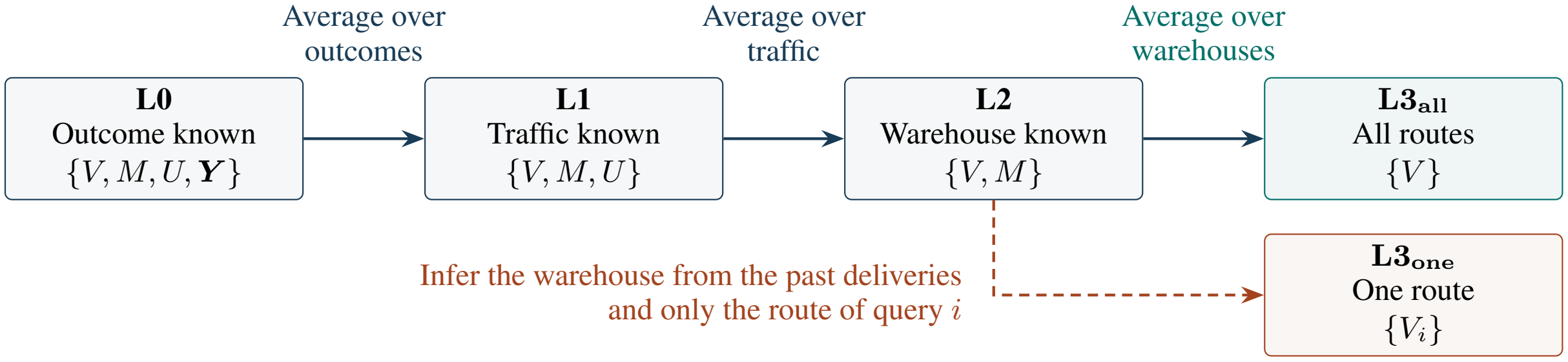

Suppose a TFM predicts whether deliveries will arrive late. It sees routes and outcomes of past deliveries (the context) and only the routes of new deliveries (the queries). The simulator picks a warehouse for each table. For each delivery it draws a route, then traffic conditions, then an outcome. The warehouse and the traffic are hidden from the model. What should the model learn from a delivery that arrived on time despite heavy traffic?

\textbf{L0.} The delivery was on time. The hard label for \emph{late} is $0$.

\textbf{L1.} In heavy traffic, this delivery had a $70\%$ chance of being late. We can train on $0.70$.

\textbf{L2.} At this warehouse, the route has heavy traffic a quarter of the time. In light traffic the delay probability is $10\%$. Averaging over traffic gives $0.25\times 0.70+0.75\times 0.10=0.25$.

\textbf{L3.} Suppose the visible table makes two warehouses equally likely. If their delay probabilities for this route are $0.25$ and $0.45$, the best prediction given that information is $0.35$.

Each step up this \emph{supervision ladder} (Figure~\ref{fig:ladder}) averages over more hidden variables. The gradient that guides each update varies from one simulated table to the next. For one query, each step keeps the expected cross-entropy and cannot increase this variance \citep{peng2026gist}. Lower variance gives a more precise gradient from the same number of tables.

Training, however, averages gradients over many queries. Two rows can push a parameter in opposite directions, so their fluctuations partly cancel. A target that makes each row's gradient less noisy can weaken this cancellation and make the average \emph{noisier}. Whether it does depends on the information each row's target uses. At L3, the other routes help identify the warehouse. We can compute L3 from the full table or separately for each query. Both are exact, but only the first is guaranteed not to increase the variance of the average. \citet{peng2026gist} prove the guarantee when all queries use the same information. We ask how much the variance can grow otherwise, and how to climb the ladder when exact targets are too expensive.

\textbf{Contributions.}
\begin{itemize}\setlength{\itemsep}{1pt}
\item A supervision ladder for TFMs. Climbing it never increases gradient variance when all rows share the information their targets use (Section~\ref{sec:setup}).
\item Algorithms that climb the ladder with few samples by reusing the simulator's draw, with a sharp bound on the variance a pool of $m$ candidates leaves (Section~\ref{sec:pool}).
\item Sharp limits when rows use different information: a factor $(q+1)^2/(4q)$ for rowwise posterior predictive targets and a safe mixing weight $2/(1+L)$ under class quotas (Sections~\ref{sec:point}--\ref{sec:quota}).
\item Experiments with exact gradients on a finite prior, the native nanoTabPFN prior and 38 TabArena datasets that show both the savings and the predicted increases (Section~\ref{sec:experiments}).
\end{itemize}

\section{The supervision ladder}\label{sec:setup}
\textbf{Tables.} The \emph{mechanism} $M$ specifies the rules that generate a table. In our example, it describes a warehouse, including how often it uses each route and how traffic affects delays. The simulator draws $M$, a labeled context $\dataset$, features $\bs X=(X_1,\ldots,X_q)$ for $q$ queries and their labels $\bs Y=(Y_1,\ldots,Y_q)$ in $\{1,\ldots,K\}^q$. We collect intermediate variables such as traffic in $U$. All probabilities account for any filtering or preprocessing before training, and $q$ is fixed.

\textbf{What the model sees.} Let $V$ be the full model input: the context, the query features and any independent randomness in the forward pass. Write $V_i$ for the part used to predict query $i$. A model that handles one query at a time uses $V_i=(\dataset,X_i)$. A model that processes all queries together may use $V_i=V$.

\textbf{What the model learns from.} A \emph{teacher} supplies a target $T_i$ for each query, either the one-hot label $Z_i=e_{Y_i}$ or a vector of class probabilities. Only the teacher sees simulator variables. At parameters $\theta$, let $p_i$ be the model's predicted class probabilities and $J_i$ the Jacobian of its logits at $V_i$. Holding the targets fixed, the cross-entropy and its gradient are
\begin{equation}\label{eq:grad}
 \ell_T=-\frac1q\sum_i T_i\T\log p_i,\quad
 G_T=\frac1q\sum_i J_i\T(p_i-T_i).
\end{equation}
We assume finite expected losses and finite second moments of the gradients.

\textbf{Levels of supervision.} We describe a teacher by the set $\mathcal I$ of variables it knows.\footnote{Formally, $\mathcal I$ stands for the $\sigma$-field these variables generate, and conditional probabilities are regular versions. All results hold for nested $\sigma$-fields that contain the one generated by $V$.} Its target is the vector of class probabilities given that information, $T_i(\mathcal I)=\big(P(Y_i=c\mid\mathcal I)\big)_{c=1}^K$. Knowing the label itself gives $T_i=Z_i$.

\begin{definition}[Supervision ladder]\label{def:ladder}
The four levels use the information sets
\begin{align*}
 \mathrm{L0}:\ \ &\mathcal I_0=\{V,M,U,\bs Y\}, &\mathrm{L1}:\ \ &\mathcal I_1=\{V,M,U\},\\
 \mathrm{L2}:\ \ &\mathcal I_2=\{V,M\}, &\joint:\ \ &\mathcal I_3=\{V\}.
\end{align*}
Each step forgets simulator variables but keeps the full input $V$. A teacher is \emph{common} if it uses the same information set for every query.
\end{definition}

Algorithm~\ref{alg:ladder} computes L0--L2 when rows are i.i.d.\ given $M$ and the selection of tables ignores the queries. L1 conditions on the row's hidden variables, while L2 sums over their possible values. At L3 the teacher averages the predictions of all mechanisms, weighting each by its probability given the visible table. This gives the \emph{posterior predictive distribution}. Section~\ref{sec:pool} shows how to approximate it.

\begin{algorithm}[t]
\caption{Ladder targets L0--L2 for one table}\label{alg:ladder}
\begin{algorithmic}[1]
\STATE Draw a mechanism $M$ \hfill (\emph{warehouse})
\FOR{each context and query row $i$}
\STATE Draw $(U_i,X_i,Y_i)\sim P_M$ \hfill (\emph{traffic, route, outcome})
\ENDFOR
\FOR{each query $i$ and class $c$}
\STATE L0: $T_i(c)=\one\{Y_i=c\}$
\STATE L1: $T_i(c)=P_M(Y_i=c\mid U_i,X_i)$
\STATE L2: $T_i(c)=\sum_u P_M(u,X_i,c)\big/\sum_{u,y}P_M(u,X_i,y)$
\ENDFOR
\end{algorithmic}
\end{algorithm}

\textbf{Two ways to compute L3.} The teacher $\joint$ conditions on the full input $V$, including every query's features. The teacher $\point$ uses only what the model sees for query $i$, with target $P(Y_i=c\mid V_i)$. For a model that treats queries separately, $\point$ uses different information for each query, so it is not common (Figure~\ref{fig:ladder}).

\begin{proposition}[Averaging with shared information, cf.\ \citealp{peng2026gist}]\label{prop:projection}
(a) Any targets with $\E[T_i\mid V_i]=\E[Z_i\mid V_i]$ for all $i$ give the same expected loss and mean gradient as hard labels.
(b) Consider two common teachers: a finer one that knows $\Ifine$ and a coarser one that knows only $\Icoarse$, where $V\in\Icoarse\subseteq\Ifine$. Their gradients $\Gfine$ and $\Gcoarse$ from \eqref{eq:grad} satisfy
\begin{equation}\label{eq:proj}
 \begin{aligned}
 &\Cov(\Gfine)-\Cov(\Gcoarse)\\
 &\quad=\E[(\Gfine-\Gcoarse)(\Gfine-\Gcoarse)\T]\succeq 0.
 \end{aligned}
\end{equation}
\end{proposition}
\begin{proof}
Given $V_i$, both $p_i$ and $J_i$ are fixed. Taking expectations in \eqref{eq:grad} proves (a). Given $\Icoarse$, these quantities are fixed for \emph{all} queries, so $\E[\Gfine\mid\Icoarse]=\Gcoarse$ by the tower property. Hence $\Gfine-\Gcoarse$ has mean zero given $\Icoarse$ and is uncorrelated with $\Gcoarse$. Expanding the covariance of $\Gfine=\Gcoarse+(\Gfine-\Gcoarse)$ gives \eqref{eq:proj}.
\end{proof}
Equation~\eqref{eq:proj} says that variance cannot increase in \emph{any} direction in parameter space, and the reductions add up along the ladder. Conditioning \eqref{eq:grad} on $V$ shows likewise that $\joint$ minimizes the gradient covariance among targets with $\E[T_i\mid V]=\E[Z_i\mid V]$.

\textbf{Which prediction is best for one row?}
The best prediction given $V_i$ is $p_i^\star=\E[Z_i\mid V_i]$, which is exactly the $\point$ target. For every teacher in Proposition~\ref{prop:projection}(a), the expected excess loss is $q^{-1}\sum_i\E[\KL(p_i^\star\|p_i)]$, which vanishes at $p_i=p_i^\star$. Yet $p_i^\star$ itself can raise the variance of the \emph{average} gradient when $V_i$ omits other rows' features (Section~\ref{sec:point}).

\section{Climbing the ladder with the simulator's draw}\label{sec:pool}
Exact L3 sums over every mechanism the prior can produce, weighting each by how well it explains the visible table. For most simulators this is intractable, and reweighting mechanisms sampled from the prior is biased at any finite sample size. One fact helps. The mechanism that generated the table is itself an exact sample from the posterior given the visible table \citep{grosse}. Every simulated table therefore comes with one posterior sample for free. We show two ways to use it.

\textbf{Setting.} Take a finer and a coarser common teacher such that the finer one knows everything the coarser one knows plus a simulator variable $S$, that is, $\Ifine=\Icoarse\cup\{S\}$. For the step from L2 to $\joint$, $S$ is the mechanism $M$ and $\Icoarse=\{V\}$. For the step from L1 to L2, $S$ is $U$. Write $T(s)$ for the finer target computed with $S=s$. Let $\pi(s)=P(S=s\mid\Icoarse)$ be the posterior of $S$ given what the coarser teacher knows, read as a density if $S$ is continuous. The coarser target averages $T(s)$ over $\pi$. The value $S_\star$ that the simulator actually drew is a sample from $\pi$.

\subsection{A pool of candidates}
Algorithm~\ref{alg:pool} keeps the original draw and adds $m-1$ independent proposals from a distribution $\nu$ that is positive wherever $\pi$ is. It weights each candidate by the importance ratio $w(s)=\pi(s)/\nu(s)$, whose normalizing constant cancels. With proposals from the prior, the weight is the likelihood of the visible data. For rows that are i.i.d.\ given $s$, this is $P_s(\dataset)\prod_i P_s(X_i)$ for $\joint$. Keeping the original draw makes the pool unbiased for every $m$. Without it, self-normalized importance sampling is biased at finite $m$ \citep{cardoso}.

\begin{algorithm}[t]
\caption{Pooled target that keeps the simulator's draw}\label{alg:pool}
\begin{algorithmic}[1]
\REQUIRE original draw $S_\star$, proposal $\nu$, pool size $m$, finer target $s\mapsto T(s)$
\STATE $S_1\gets S_\star$
\FOR{$j=2,\ldots,m$}
\STATE Draw $S_j\sim\nu$ independently
\ENDFOR
\STATE $w_j\gets\pi(S_j)/\nu(S_j)$, up to a common constant
\STATE \textbf{return} $T^{(m)}=\sum_{j=1}^m w_jT(S_j)\big/\sum_{j=1}^m w_j$
\end{algorithmic}
\end{algorithm}

\begin{theorem}[Finite-pool bound]\label{th:pool}
Compute the targets $T^{(m)}$ of all queries from one shared pool (Algorithm~\ref{alg:pool}), and let $G_m$ be the resulting gradient. Then $\E[G_m\mid\Icoarse]=\Gcoarse$, and each added candidate can only lower the variance,
\begin{equation}
 \Cov(G_m\mid\Icoarse)-\Cov(G_{m+1}\mid\Icoarse)\succeq0.\label{eq:pooldiff}
\end{equation}
If $w\le R$ wherever $\nu$ is positive, then
\begin{equation}\label{eq:rate}
 \Cov(G_m\mid\Icoarse)\preceq\rho_m(R)\,\Cov(\Gfine\mid\Icoarse),
\end{equation}
where $\rho_m(R)=\frac Rm\big[1-(1-1/R)^m\big]$. The factor $\rho_m(R)$ is sharp for every $R\ge1$ and integer $m\ge1$.
\end{theorem}

\begin{figure*}[t]
\centering
\includegraphics[width=\textwidth]{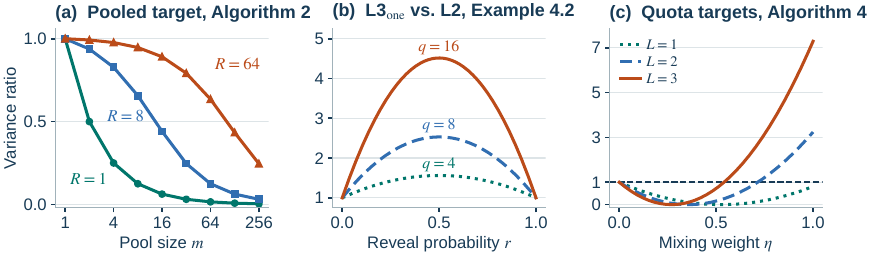}
\caption{Worst-case variance ratios. Values below one favor the new target. (a)~Algorithm~\ref{alg:pool}: largest fraction of the removable variance $\Cov(\Gfine\mid\Icoarse)$ left by a pool of size $m$ with importance weights at most $R$ (Theorem~\ref{th:pool}). (b)~$\point$ relative to L2 in Example~\ref{ex:reveal} as the reveal probability $r$ varies (Theorem~\ref{th:feature}). (c)~Algorithm~\ref{alg:quota} relative to hard labels as the mixing weight $\eta$ varies, when at least $L$ of $L+1$ Bernoulli$(0.1)$ rows must be positive (Theorem~\ref{th:quota}).}\label{fig:limits}
\end{figure*}

\textbf{What does the theorem bound?}
Given what the coarser teacher knows, the finer gradient still varies with the unknown $S$. Its conditional covariance $\Cov(\Gfine\mid\Icoarse)$ is exactly the variance that moving up to the coarser level removes, by \eqref{eq:proj}. The theorem bounds the fraction of it that a pool of $m$ candidates leaves behind. The constant $R$ measures how poorly the proposals cover the posterior. If they already follow $\pi$, then $R=1$ and the factor is $1/m$, as for $m$ independent posterior samples. In general, $\rho_m(R)=\E[1/B]$ for $B=1+\mathrm{Binomial}(m-1,1/R)$. The pool is thus at least as good as averaging the original draw with $B-1$ extra exact posterior samples, where each proposal counts as one with probability $1/R$, as in rejection sampling. Little is gained until $m$ is comparable to $R$ (Figure~\ref{fig:limits}a). As $m\to\infty$ the target converges to the coarser one, even for unbounded weights.

\begin{proof}[Proof idea]
Shuffle the pool. By Bayes' rule, the probability that position $j$ holds the original draw is proportional to $w(S_j)$. So $G_m$ is the conditional mean of $\Gfine$ given the unordered pool, and \eqref{eq:pooldiff} follows as in \eqref{eq:proj}. For \eqref{eq:rate}, accepting each proposal with probability $w/R$ yields $B$ i.i.d.\ posterior draws, and hiding which were accepted can only lower the variance. Appendix~\ref{app:poolproof} gives the full proof and the sharp case.
\end{proof}

The original draw matters most when only a fraction $a$ of proposals pass a yes-or-no consistency check. Then $R=1/a$ and the bound is exact. If $ma$ is small, the original is usually the only candidate that passes.

\subsection{A Markov chain started at the simulator's draw}
We can also start a Markov chain at $S_\star$ and use any transition kernel that leaves $\pi$ invariant (Algorithm~\ref{alg:chain}). Because the chain starts at a posterior sample, every state has the right distribution given $\Icoarse$. Any fixed average of the resulting targets therefore has the right mean. By Jensen's inequality in each gradient direction, its conditional covariance cannot exceed $\Cov(\Gfine\mid\Icoarse)$, even though the states are dependent. A chain that never moves gives no gain.

\begin{algorithm}[t]
\caption{Chain target started at the simulator's draw}\label{alg:chain}
\begin{algorithmic}[1]
\REQUIRE original draw $S_\star$, kernel $K$ that leaves $\pi$ invariant, number of steps $k$, finer target $s\mapsto T(s)$
\STATE $S^{(0)}\gets S_\star$
\FOR{$t=1,\ldots,k$}
\STATE Draw $S^{(t)}$ by one step of $K$ from $S^{(t-1)}$
\ENDFOR
\STATE \textbf{return} $\frac1k\sum_{t=1}^k T(S^{(t)})$
\end{algorithmic}
\end{algorithm}

In our discrete prior, $M=(\mathcal G,\alpha,Q)$ consists of a causal graph, a concentration parameter and probabilities over the possible responses of each row. Our kernel keeps $(\mathcal G,\alpha)$ fixed. Each step imputes the query labels, samples each row's response type and redraws $Q$ from its Dirichlet posterior given the counts \citep{zhang}. We call the resulting average of $k$ L2 targets \emph{L2.5-$k$}. It never changes the graph or the concentration, so it moves toward $\joint$ without reaching it (Appendix~\ref{app:construct}).

\section{When better predictions make the average gradient noisier}\label{sec:point}
Whether the best prediction for each row raises the variance of the table gradient depends on how much the gradients of two rows move together.

Fix the context $\dataset$ and draw $M$ from its posterior given $\dataset$. Assume the queries are i.i.d.\ given $M$ and the same deterministic model predicts each from $V_i=(\dataset,X_i)$. All moments below condition on $\dataset$. Pick any direction in parameter space. Let $h(M,X)$ be one row's L2 gradient in that direction, with its mean subtracted. By \eqref{eq:grad}, switching to $\point$ replaces $h$ by $\E[h\mid X]$. Each row's gradient is averaged over the mechanisms that are plausible given the context and that row alone.

Write $\bar h_q$ for the average over $q$ queries. Its variance has $q$ diagonal terms and $q(q-1)$ terms for pairs of distinct rows. Conditional independence given $M$ yields
\begin{equation}\label{eq:two}
 q\Var(\bar h_q)=\underbrace{\E[h^2]}_{a(h)}
       +(q-1)\underbrace{\E[\E[h\mid M]^2]}_{b(h)} .
\end{equation}
The variance of one row, $a$, can only fall, but the covariance of two rows, $b$, can rise, and $b$ carries a weight of $q-1$. If $a$ falls by $\Delta a$ and $b$ rises by $\Delta b>0$, the table variance increases exactly when $q>1+\Delta a/\Delta b$. The same test applies after summing over parameter coordinates. How large can the increase be?

\begin{theorem}[Single-query posterior predictive]\label{th:feature}
For $q\ge1$,
\begin{equation}\label{eq:factor}
 \Cov(G_{\point}\mid\dataset)\preceq
 \frac{(q+1)^2}{4q}\,\Cov(G_{\mathrm{L2}}\mid\dataset).
\end{equation}
A binary classification problem attains this bound. For a fixed finite distribution of $(M,X)$ with nonconstant $X$, define the operator $K_X f=\E\big[\E[f(X)\mid M]\mid X\big]$ on mean-zero functions of $X$. The smallest factor that holds for these features and every label distribution and classifier is
\begin{equation}\label{eq:channel}
 C_q=1+\frac{(q-1)^2}{q}
   \max_{\lambda\in\mathrm{spec}(K_X)}\lambda(1-\lambda),
\end{equation}
where $\mathrm{spec}(K_X)$ is the set of eigenvalues of $K_X$. If $C_q>1$, mixing \emph{any} fixed positive fraction of $\point$ into L2 can increase variance.
\end{theorem}

The eigenvalues of $K_X$ measure how much one row's features reveal about the mechanism, from $0$ for nothing to $1$ for everything. If $X$ tells us nothing about $M$ or identifies it, $K_X$ is zero or a projection and $C_q=1$. The increase is largest for partly informative features, with eigenvalues near $1/2$.

\begin{proof}[Proof idea]
For one row the variance is the squared $L^2$ norm of the centered gradient. For the table, \eqref{eq:two} gives extra weight to the part of $h$ predictable from $M$. Write $\Pi_Mh=\E[h\mid M]$, $\Pi_Xh=\E[h\mid X]$ and $W=I+(q-1)\Pi_M$. Then $q\Var(\bar h_q)=\langle h,Wh\rangle$. The largest variance ratio over $h$ is the squared operator norm of $W^{1/2}\Pi_XW^{-1/2}$. Appendix~\ref{app:operator} computes it from $K_X$ and proves \eqref{eq:channel}. Each eigenvalue lies in $[0,1]$, so $\lambda(1-\lambda)\le1/4$ gives \eqref{eq:factor}.
\end{proof}

\begin{example}[A feature that sometimes reveals the answer]\label{ex:reveal}
Choose $M$ uniformly from $\{-1,1\}$ and give every row the label $Y=(M+1)/2$. Independently for each row, the feature reveals $X=M$ with probability $0<r<1$ and is $X=0$ otherwise. Here $K_X X=rX$. Set $c=(1-1/q)r$ and use the binary logit $2\theta(c-\one\{X\ne0\})$ at $\theta=0$. The hard-label and L2 gradients then both equal $h=X-cM$. A revealed row contributes $(1-c)M$ and a hidden row contributes $-cM$, so for $q>1$ these contributions partly cancel. Under $\point$, a hidden row gets target $1/2$ and contributes zero, which removes the cancellation. At $r=1/2$ the variance ratio reaches $(q+1)^2/(4q)$, or $4.52$ for 16 queries (Figure~\ref{fig:limits}b). Under $\joint$, one revealed sign determines \emph{every} label. Only a completely hidden table changes its gradient, which becomes zero.
\end{example}

\textbf{Is a more expensive target worth computing?}
For L0 and L2 the cross-row term $b$ is identical. Their variance difference therefore shrinks as $1/q$. This gives a simple cost test.

\begin{corollary}[When L2 pays for itself]\label{cor:price}
With the context fixed, sum $a$ and $b$ in \eqref{eq:two} over parameter coordinates. Call the resulting terms $a_0,a_2$ at L0 and L2 and $b$ for their shared term. Suppose L2 costs $1+\rho$ times as much per table. For independent tables and a budget that buys whole numbers of tables under both schemes, L2 lowers the sum of variances of the estimated mean gradient exactly when
\[
             \rho\,[a_2+(q-1)b]<a_0-a_2.
\]
\end{corollary}
\begin{proof}
Both teachers have the same gradient expectation conditional on $M$. Apply \eqref{eq:two} to the two traces and divide by the corresponding number of tables.
\end{proof}
If $b>0$, the extra cost we can afford tends to zero as $q$ grows. Averaging over mechanisms can change $b$ itself, so we measure the two steps separately in Section~\ref{sec:experiments}.

\section{When the simulator requires examples of every class}\label{sec:quota}
Suppose a simulator keeps only tables with at least one late delivery. To compute the probability of delay for a given row, we can hold all other labels fixed. If every other delivery was on time, this one must be late. Otherwise the rule imposes no restriction. For minimum class counts, or \emph{quotas}, Algorithm~\ref{alg:quota} computes such targets in one pass and mixes them into the hard labels with weight $\eta$. Can we replace \emph{all} labels this way without raising variance?

\begin{algorithm}[t]
\caption{Quota-conditioned targets}\label{alg:quota}
\begin{algorithmic}[1]
\REQUIRE labels $Y_1,\ldots,Y_q$, class probabilities $p_i^0$ before selection, quotas $\ell_c$, rows $\mathcal A$, weight $\eta\in[0,1]$
\STATE $N_c\gets|\{i:Y_i=c\}|$ for every class $c$
\FOR{each row $i\in\mathcal A$}
\IF{$N_{Y_i}=\ell_{Y_i}$}
\STATE $t_i\gets Z_i$ \hfill (\emph{label forced by the quota})
\ELSE
\STATE $t_i\gets p_i^0$
\ENDIF
\STATE $T_i\gets(1-\eta)Z_i+\eta\, t_i$
\ENDFOR
\STATE \textbf{return} $T_i$ for $i\in\mathcal A$ and $T_i=Z_i$ otherwise
\end{algorithmic}
\end{algorithm}

Fix the input and the simulator state before the label draws. Write the gradient as $G=\sum_i h_i(Y_i)$, including the factor $1/q$ in $h_i$. Let $r_i=h_i(Y_i)-\E[h_i(Y_i)\mid \bs Y_{-i}]$ be the part of row $i$'s gradient left unexplained by all other labels. Algorithm~\ref{alg:quota} gives the gradient $G_\eta=G-\eta\sum_{i\in\mathcal A}r_i$. For any joint law, each $r_i$ is uncorrelated with functions of the other labels. In any scalar direction,
\begin{equation}\label{eq:resid}
 \begin{aligned}
 &\Var(G_\eta)-\Var(G)\\
 &\quad=-2\eta\sum_{i\in\mathcal A}\E[r_i^2]+\eta^2\E\Big[\Big(\sum_{i\in\mathcal A}r_i\Big)^2\Big].
 \end{aligned}
\end{equation}
Cauchy--Schwarz bounds the last moment by $q\sum_{i\in\mathcal A}\E[r_i^2]$. Thus $\eta\le2/q$ always prevents an increase. For quotas we can often use a much larger weight.

\begin{theorem}[How much of each label can we replace?]\label{th:quota}
Let $Q=\prod_i p_i^0$ be a product of categorical laws before selection. Accept if $C=\{N_c\ge\ell_c\text{ for all }c\}$, where $N_c$ counts class $c$, the $\ell_c$ are nonnegative integers, $L=\max_c\ell_c\ge1$, and $Q(C)>0$. Under $P=Q(\cdot\mid C)$, for any set $\mathcal A$ of rows fixed before observing the labels,
$\E_P G_\eta=\E_P G$ and
\[
 \Cov_P(G_\eta)\preceq\max\{1,[1-\eta(1+L)]^2\}\Cov_P(G).
\]
This bound is sharp for each $L$. The largest weight guaranteed to avoid an increase is $2/(1+L)$. Full replacement has this guarantee exactly when $L=1$.
\end{theorem}

In words, when each class must appear at least once, Algorithm~\ref{alg:quota} can replace every label without raising variance. With larger quotas, whether a row is forced depends on the other rows, and the softened rows become correlated. For the proof, a pair of residuals can contribute to the cross terms in \eqref{eq:resid} only when removing both rows leaves one class short by one. Counting these pairs replaces $q$ by $1+L$ in the moment bound (Appendix~\ref{app:quota}).

\textbf{Why does a quota of two change the answer?}
Take $q=L+1$ independent Bernoulli$(p)$ queries and require at least $L$ positives. With exactly $L$ positives, all of them are forced and the conditional probabilities sum to $L+p$. With $L+1$ positives, none is forced and the sum falls to $(L+1)p$. A change of one in the hard count becomes a change of $-L(1-p)$. The variance ratio is $L^2(1-p)^2$, already $3.24$ at $L=2$ and $p=0.1$ (Figure~\ref{fig:limits}c). Taking $L=q-1$ and $p\downarrow0$ also shows that the general threshold $2/q$ is sharp for $q\ge2$.

Requiring each class once therefore cannot explain a variance increase under the theorem's assumptions. Fitting cutoffs, retrying splits or falling back to a hard label based on the sampled outcome can change this calculation.

\section{Experiments}\label{sec:experiments}
We first measure gradient variance at fixed weights. We then ask whether changing the targets saves training steps and improves predictions on real tables. We use variants of nanoTabPFN \citep{pfefferle2025nanotabpfn}. Throughout, we report the sum of variances over all model parameters, also called the \emph{trace} of the gradient covariance. Appendix~\ref{app:experiments} gives the protocols.

\subsection{How often does an exact probability increase variance?}\label{sec:exp-finite}
We choose uniformly among 4,096 discrete structural causal models (SCMs), each with four binary features and a binary label. With only 32 possible rows per mechanism, we can compute L2 and $\point$ exactly. We sample 1,024 contexts each of size $N=8$ and $N=32$. We freeze three transformers trained on hard labels from the original prior. For each context, we differentiate the logit difference for all 16 feature vectors. Summing over mechanisms and features then gives both terms in \eqref{eq:two} without sampling query gradients.

\begin{figure*}[t]
\centering
\includegraphics[width=\textwidth]{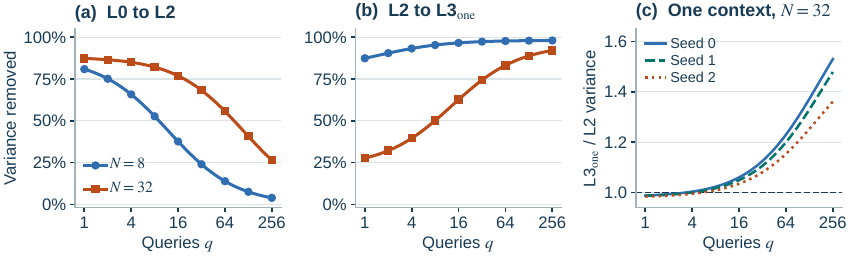}
\caption{How the number of queries $q$ affects gradient variance on the finite prior. (a,b)~Fraction of variance removed by each step, using traces averaged over contexts and models before taking ratios. (c)~One selected context with $N=32$ labeled rows. All three models have lower variance with $\point$ than with L2 for a single query. As we average more queries, each curve crosses one and L2 has lower variance.}\label{fig:conditional}
\end{figure*}

\textbf{The usual case.}
L2 removes noise from individual rows but leaves the shared term $b$ unchanged. At $N=8$, it removed $80.9\%$ of hard-label variance with one query and only $3.9\%$ with 256 (Figure~\ref{fig:conditional}a). Moving from L2 to $\point$ can also reduce $b$. With 16 queries, this step reduced mean variance by $96.6\%$ at $N=8$ and $62.6\%$ at $N=32$. No context showed an increase at $N=8$. At $N=32$, we saw increases in just two to four of the 1,024 contexts per model.

\textbf{An exception.}
For seed 0 in Figure~\ref{fig:conditional}c, the variance of one row fell from $3.432$ to $3.393$, while the covariance between rows rose from $0.0196$ to $0.0373$. By \eqref{eq:two}, four queries suffice for the increase to outweigh the saving. At $q=16$ the table variance rose by $6.1\%$.

\textbf{What if the teacher sees all 16 queries?}
On the same context, using $\joint$ reversed the effect in all three models. Relative to L2, the increases of $6.1\%$, $5.0\%$ and $3.5\%$ with $\point$ became estimated \emph{reductions} of $2.9\%$, $3.5\%$ and $4.5\%$. We selected this example by screening the final layer. Appendix~\ref{app:finite} reports the full results and the Monte Carlo calculation for $\joint$.

\subsection{Averaging over the last noise draw on 1,000-row tables}\label{sec:exp-native}
We next use the standard simulator of the nanoTabPFN pretraining benchmark \citep{ozturk2026speedrun}. This \emph{native} simulator uses a multilayer perceptron (MLP) to generate tables. Our rowwise L1 method computes the probability that a final Gaussian noise draw puts the row in each class. Where this calculation is unavailable, it keeps the hard label. Normalization, rank cutoffs, repeated splits and these fallbacks can leave different information fixed for each row. Neither Proposition~\ref{prop:projection} nor even equality of the mean gradients with L0 is then guaranteed.

\begin{figure*}[t]
\centering
\includegraphics[width=\textwidth]{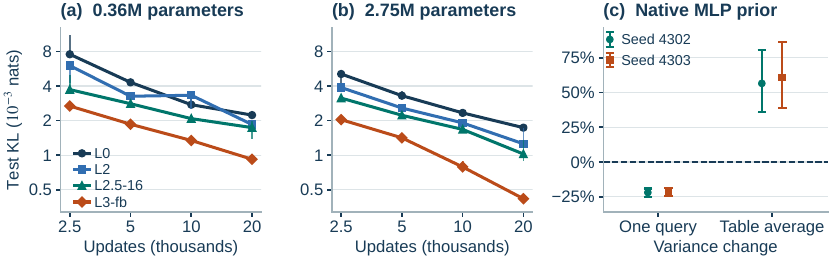}
\caption{Training progress and gradient variance. (a,b)~Median test KL over three seeds on the discrete prior. Lower is better. Each run length was tuned separately. Vertical lines show the range across seeds. (c)~Percentage change in variance from hard labels to rowwise L1 on the native prior at fixed weights, for a single query and for the average over a table. Intervals come from resampling pairs of tables.}\label{fig:evidence}
\end{figure*}

We trained two models for 48,000 updates with this method, froze their weights and computed gradients for both targets on the same 1,024 fresh tables. Compared with hard labels, variance for a randomly chosen query fell by $22.0\%$ and $21.6\%$. For the table average, it \emph{rose} by $56.6\%$ and $60.9\%$ (Figure~\ref{fig:evidence}c). The respective 95\% paired bootstrap intervals for the increase were $[35.9,80.9]\%$ and $[38.9,86.7]\%$. This measures the combined effect of the implementation choices, not which choice caused the increase.

\textbf{Does a shared pool pay for itself?}
On 512 separate tables, we ran Algorithm~\ref{alg:pool} on the final noise draw wherever the simulator used an eligible rank rule, with the original draw and eight alternatives, averaging only draws consistent with the observed table. Other tables kept hard labels. Using \eqref{eq:proj}, we estimate that pooling removed $1.25\%$ and $1.13\%$ of hard-label variance. Generation plus a forward and backward pass took $2.48\%$ longer. At fixed weights and with independent tables, a relative cost increase $\rho$ requires a variance reduction above $\rho/(1+\rho)$ to improve precision per unit time. Both estimates fell short of the $2.42\%$ required here.

\subsection{How many training steps do better targets save?}\label{sec:exp-steps}
On the discrete prior, a random causal graph generates four binary features and a binary label. Each table has 4--64 context rows and 16 queries. We train models with 0.36M and 2.75M parameters for 2,500 to 20,000 updates. We tune the learning rate for each model, target and run length. On 15,000 test tables, we measure the KL divergence from an independent estimate of the posterior predictive distribution to the model's predictions.

How many steps does each target need to match the median test KL of hard labels at 20,000 steps? We interpolate on a log--log scale (Figure~\ref{fig:evidence}a,b) and divide 20,000 by that estimate. A step ratio of two means half as many updates.

For L2, the step ratios were $1.25$ for the small model and $1.71$ for the medium model. The ratios rose to $2.36$ and $2.18$ for L2.5-16 (Algorithm~\ref{alg:chain} with $k=16$) and to $5.67$ and $5.90$ for L3-fb. The latter approximates $\point$ using a large collection of sampled mechanisms, switching to L2.5-16 when too few carry substantial weight. It omits the original mechanism, so Theorem~\ref{th:pool} gives no guarantee of unbiasedness. The step ratios exclude the cost of computing these targets.

\textbf{Hidden features on 1,000-row tables.}
In the \emph{bridge prior}, a discrete SCM specifies the joint law $P_M(u,y)$ of four hidden binary features and a binary label. Each visible feature is drawn given the hidden features from a density $l_M(x\mid u)$. L1 uses the actual hidden features, $P_M(Y_i=1\mid U_i)$. L2 sums over their 16 possible values with weights $P_M(u,y)\,l_M(X_i\mid u)$, as in Algorithm~\ref{alg:ladder}. Averaging over only some hidden features gives targets between L1 and L2. Here the gains were smaller. To match the final test log loss of hard labels, the geometric mean step ratios over three paired seeds were $1.10$ for L1, $1.11$ for L2 and $1.14$ for L2.5-16. The final loss difference between L2 and L1 was $0.000005$ nats with a 95\% interval of $[-0.000132,0.000142]$. The prior, architecture and evaluation also changed, so we cannot attribute the smaller gains to table size alone.

\subsection{Transfer to real tables}\label{sec:exp-real}
We evaluate on 38 TabArena classification tasks \citep{erickson2025tabarena} following \citet{ozturk2026speedrun}. Each comparison uses the same initialization and table order for both targets. In the first, all tables come from the native simulator. In the second, half come from the bridge prior, and only that half receives soft targets. We measure the area under the ROC curve (AUC) and average its change over shared evaluations in the second half of training, then across seeds.

\begin{table}[t]
\centering
\caption{Changes from hard labels on the same training prior, in units of $10^{-3}$. Higher AUC and lower bridge log loss are better. Brackets give 95\% Student $t$ intervals across three paired seeds.}\label{tab:real}
\small
\setlength{\tabcolsep}{2pt}
\begin{tabular}{@{}lll@{}}
\toprule
Prior, target & TabArena AUC & Bridge loss\\
\midrule
Native, rowwise L1 & $+1.27\,[0.91,1.63]$ & ---\\
Mixture, L2 & $-0.22\,[-1.36,0.92]$ & $-0.35\,[-0.74,0.04]$\\
Mixture, L2.5-16 & $+0.42\,[-4.84,5.68]$ & $-0.30\,[-0.47,-0.12]$\\
\bottomrule
\end{tabular}
\end{table}

Using rowwise L1 on native tables gave a small AUC gain of $0.00127$ (Table~\ref{tab:real}). We chose the evaluation window after seeing the native runs and fixed it in advance for the mixture. In the mixture, both soft targets lowered bridge loss in every seed, yet neither gave a clear AUC gain. No mixed run reached the benchmark score of $0.80685$, so we cannot compare time to that score. The two experiments differ in both the training distribution and how often the model sees soft targets.

\section{Related work}\label{sec:related}
\textbf{Supervision for TFMs.}
Prior-data fitted networks (PFNs) learn Bayesian prediction on tasks sampled from a prior \citep{muller2022pfn}, and TabPFN applies this idea to tables \citep{hollmann2023tabpfn,hollmann2025nature}. \citet{hulskamp2026amortize} measure how closely a trained model matches a Bayesian prediction estimated by sampling. \citet{decoupled} train on separate signal and noise targets for regression. Closest to our work, \citet{peng2026gist} introduce GIST and prove that gradient variance cannot increase for a single query, or for a whole table when all queries use the same information. We bound the increase when queries use different information and show how to reach intermediate levels with few samples.

\textbf{Averaging over hidden variables.}
The state that generated a simulated observation is a draw from the posterior given that observation \citep{grosse}. Algorithm~\ref{alg:pool} uses the candidate pool of iterated sampling importance resampling at stationarity \citep{cardoso}. \citet{laitinen} study how the number of candidates affects variance over a long chain, whereas we study one target per independently simulated table. Our bound for a fixed feature distribution is related to Kantorovich's inequality \citep{newman}. For tables with a required set of labels, \citet{pham} compute class probabilities by dynamic programming. Algorithm~\ref{alg:quota} is a cheaper alternative that holds the other labels fixed.

\section{Conclusion}\label{sec:conclusion}
A training target can reduce the variance of every row's gradient and still make the average noisier, because the covariance between rows gains weight as the number of queries grows. Averaging over the same simulator variables for all rows, with the full input kept, rules this out. The simulator's own draw makes such targets affordable with a small pool or a short Markov chain.

\textbf{Practical recommendation.} Before adopting a richer target, run the check of Sections~\ref{sec:exp-finite} and~\ref{sec:exp-native}. Freeze the model, compute the competing targets' gradients on the same tables with as many queries as training uses, and compare the variance of the table-averaged gradient per unit of compute (Corollary~\ref{cor:price}). A check with a single query can give the opposite answer.

\textbf{Limitations.} Our bounds apply to raw gradients at fixed weights, not to gradient clipping, adaptive optimizers, training speed or transfer. For continuous simulators, exact probabilities may be costly and plausible alternatives to the original draw rare. The transfer comparisons use small models and three initializations per target. Whether richer targets shorten the time to a fixed score on real data at larger scales remains open.

\section*{Impact Statement}
This paper studies training targets for tabular foundation models pretrained on simulated data. Its main practical effect is on the compute needed to train such models. We do not foresee societal consequences specific to this work beyond those of machine learning on tabular data in general.

\bibliography{references}
\bibliographystyle{ladderstyle}

\newpage
\appendix
\onecolumn
\section{Constructing intermediate targets}\label{app:construct}

\subsection{What can the teacher average over?}
First decide which parts of the simulation to keep fixed. These can include draws used to generate, preprocess or select a table. Keeping a random seed that reproduces every draw would also reveal every label, leaving us at L0. Formally, we use regular conditional distributions on standard Borel spaces. Conditional probabilities on null events may be chosen arbitrarily.

Let $\mathcal M=(\bs V,\bs U,\bs F,P(\bs U))$ be an acyclic SCM with endogenous variables $\bs V$, exogenous variables $\bs U$ and structural equations $\bs F=\{f_j\}$. Here $\bs V$ denotes the variables of a row, distinct from the delivered input $V$ in the main text. For finite variables a response type $R_j$ indexes a map from configurations of the parents $\bs{pa}(j)$ to values of variable $j$ \citep{duarte,maringgele}. We group vertices into \emph{districts} $D$, each a single vertex or a pair with a shared hidden cause. We draw response types independently across districts and jointly from $Q_D$ within each district. For a fixed $M$, evaluating the equations in topological order gives
\begin{equation}\label{eq:push}
 P_M(\bs v)=\prod_D\sum_{\bs r_D} Q_D(\bs r_D)
   \prod_{j\in D}\one\{r_j(\bs v_{\bs{pa}(j)})=v_j\}.
\end{equation}
Each indicator checks one equation at the parent values in $\bs v$. All checks must pass to produce $\bs v$. Within a district we sum the probabilities of the types that pass. Independence across districts gives the product. Counting compatible types as equally likely would generally change \eqref{eq:push}.

If only $Y$ is missing, factors that do not depend on $Y$ cancel when we normalize. We need the district containing $Y$ and those containing its children. For example, with a binary $Y$ and one observed child $X$ in an unconfounded two-node model, L2 is proportional to $P_M(Y)P_M(X\mid Y)$. Using only $P_M(Y)$ would ignore what $X$ tells us. With hidden variables, as in the bridge prior of Section~\ref{sec:exp-steps}, we also sum over their possible values. The context labels stay fixed.

\paragraph{Averaging over the last noise draw.}
Suppose a score is $\mu+\sigma E$ with $\sigma>0$ and $E$ standard normal independent of the retained pre-draw state. With fixed cutoffs $-\infty=b_0<\cdots<b_K=\infty$ the probability of class $c$ is
\[
 \Phi((b_c-\mu)/\sigma)-\Phi((b_{c-1}-\mu)/\sigma).
\]
This gives a common L1 if the other observations and the table selection rule tell us nothing further about the noise. Otherwise let $L(s)$ be the likelihood of the observations and acceptance given score $s$ and the state before drawing the noise. Multiply the Gaussian density by $L(s)$ and normalize before integrating over each class. If the simulator fits the cutoffs, varying one score can move those cutoffs. Holding the other labels fixed for each row leads to the calculation in Section~\ref{sec:quota}.

\paragraph{Keeping track of the first occurrence of each class.}
For independent labels before selection, we can keep a little extra information to make the rows independent again. Choose an order independently of the labels. For each required class $c$, record the positions of its first $\ell_c$ occurrences. These positions must keep their labels. Every other position before the last recorded occurrence of $c$ must exclude $c$. These restrictions are sufficient as well as necessary, since they fix exactly the recorded positions.

Let $A_i$ be the labels still allowed at row $i$. Every assignment in $\prod_i A_i$ gives the same record and satisfies the quotas. We can therefore normalize each row separately,
\[
             T_i(c)=\frac{p_i^0(c)\one\{c\in A_i\}}
                              {\sum_{d\in A_i}p_i^0(d)} .
\]
All rows use the same record, so Proposition~\ref{prop:projection} applies for any quotas. To account for earlier failed splits with fixed permutations, also record the first occurrence of every class on both sides of each attempted split. Mark a class absent if it occurs nowhere on that side, which excludes it from every row there. Intersecting these restrictions still gives a Cartesian product. This suffices when every remaining selection check depends only on which classes appear.

\subsection{From the true mechanism to the posterior}
\textbf{Gibbs transitions.} For the discrete prior, condition on the structure, concentration, context and all query features. In each sweep, draw the missing query labels given their features and $Q$, then draw each row's response types given its completed cell using the normalized summands in \eqref{eq:push}. With independent symmetric Dirichlet priors, the updated district law is
\[
 Q_D\mid\text{types}\sim\operatorname{Dirichlet}
            \big((\alpha+n_D(\bs r_D))_{\bs r_D}\big),
\]
where $n_D$ counts row assignments. Each step draws one block of variables given the others. Since the other blocks have the correct marginal distribution, this restores the joint posterior. In the emission model, sample the latent cell with weight $P_M(u,y)l_M(x\mid u)$, restricting $y$ at context rows, before updating the types. The experiments also hold emission parameters fixed. The sampled labels help update the mechanism. We train on averages of the resulting probabilities.

\textbf{Changing the graph.} To average over structures too, let $s$ include the structure and continuous parameters and write $d(s)$ for their unnormalized posterior density on the disjoint union of parameter spaces. For a common dominating measure and proposal density $a(s'\mid s)$, accept $s'$ with probability $\min\{1,d(s')a(s\mid s')/[d(s)a(s'\mid s)]\}$ on proposals with positive denominator. The accepted flow is the minimum of the forward and reverse proposal flows, so it is symmetric. For example, proposing a new mechanism from the prior cancels the prior terms. If few mechanisms fit the data well, the chain may rarely accept. A chain that keeps the graph fixed cannot explore other structures, however quickly it updates the parameters.

\paragraph{What a fixed number of sweeps guarantees.}
Fix a gradient direction and let $\gamma_j$ be the conditional covariance between its values $j$ steps apart in a stationary chain. The variance of its average over $k$ sweeps is
\[
 \frac{1}{k^2}\left[k\gamma_0+2\sum_{j=1}^{k-1}(k-j)\gamma_j\right].
\]
This follows by grouping the $k^2$ covariance terms by their lags. The mean is correct for every fixed length when we average over the simulator's draw. Repeating the chain from one fixed mechanism need not give this mean. Choosing when to stop based on the observed chain can also change the mean.

\section{Proof of Theorem~\ref{th:pool}}\label{app:poolproof}
Fix $\Icoarse$. All statements below are conditional on it. Shuffle the pool uniformly at random so that we cannot tell which draw is the original. By Bayes' rule, the probability that position $j$ holds the original is proportional to $w(S_j)$. Thus $G_m$ is the conditional mean of $\Gfine$ given the unordered pool, counting duplicates. In particular, $\E[G_m\mid\Icoarse]=\E[\Gfine\mid\Icoarse]=\Gcoarse$. Adding an independent draw from $\nu$ gives no further information about the original. Forgetting which draw we added then gives $\E[G_m\mid\text{pool of size }m+1]=G_{m+1}$. As in the proof of Proposition~\ref{prop:projection},
\[
 \Cov(G_m\mid\Icoarse)-\Cov(G_{m+1}\mid\Icoarse)
 =\E[(G_m-G_{m+1})(G_m-G_{m+1})\T\mid\Icoarse]\succeq0,
\]
which proves \eqref{eq:pooldiff}.

Now mark the original and independently mark each alternative $s$ with probability $w(s)/R$. There are $B=1+\mathrm{Binomial}(m-1,1/R)$ marks. A marked alternative has density proportional to $\nu(s)w(s)=\pi(s)$. Given their shuffled positions, the marked states are therefore i.i.d.\ from $\pi$, and each is equally likely to be the original. Revealing the marks thus gives a new estimate, the average of $B$ conditionally independent copies of $\Gfine$. Its covariance is $\E[1/B]\Cov(\Gfine\mid\Icoarse)$. The pooled gradient $G_m$ is the conditional mean of this estimate given the unordered pool, so hiding the marks can only reduce the covariance. Integrating $\E[x^{B-1}]=(1-1/R+x/R)^{m-1}$ over $x\in[0,1]$ gives $\E[1/B]=\rho_m(R)$ and hence \eqref{eq:rate}.

For sharpness, let $\pi$ be $\nu$ restricted to a set $A$ with $\nu(A)=1/R$, so that $w=R$ on $A$ and $w=0$ elsewhere. Membership in $A$ then reveals the marks, and the inequality becomes an equality. A nonconstant binary label on $A$ gives positive variance.

\paragraph{An exact identity for the finite pool.}
Fix $\Icoarse$ and let $f$ be a centered component of the original gradient. For this calculation let $S_{1:m}$ be $m$ i.i.d.\ draws from $\nu$. The density of the shuffled pool relative to $\nu^m$ is $\sum_j w(S_j)/m$. Integration gives the residual variance
\begin{equation}
 \frac1m\E_{\nu^m}
 \left[\frac{\big(\sum_j w(S_j) f(S_j)\big)^2}
                  {\sum_j w(S_j)}\right],
 \qquad 0/0:=0 .
\end{equation}
If $R=1$, the proposals already follow the posterior and averaging leaves exactly $1/m$ of the original variance. If only proposals in $A$ pass, then $R=1/\nu(A)$ for $\nu(A)>0$. As $\nu(A)$ shrinks, the gain can become arbitrarily small at any fixed $m$. Computing the pooled target of Algorithm~\ref{alg:pool} requires neither the normalizing constant nor $R$. The guarantee uses a shared pool and the likelihood of the whole table. Reusing candidates across tables can make their gradients dependent. The cost calculation in Section~\ref{sec:exp-native} assumes fresh draws for each table.

\section{Proof details for the single-query bound}\label{app:operator}
\textbf{Reducing the problem to one operator.} Fix $\dataset$. On the space $L^2_0(M,X)$ of centered square-integrable functions, $\Pi_M$ and $\Pi_X$ are the orthogonal projections onto functions of $M$ and $X$, respectively. Conditional independence gives $\E[h_i h_j]=\E[(\Pi_Mh)^2]$ for $i\ne j$ by integrating over $M$. The gradient of $\point$ is $\Pi_Xh$ after centering because the predictions and Jacobians at fixed context are functions of $X$. The largest ratio of $\langle \Pi_Xh,W\Pi_Xh\rangle$ to $\langle h,Wh\rangle$ over nonzero $h$ is thus $\|W^{1/2}\Pi_XW^{-1/2}\|^2$ by setting $g=W^{1/2}h$.

Let $\mathcal B=\operatorname{ran}\Pi_X$ and let $J:\mathcal B\to L^2_0(M,X)$ be inclusion, so $JJ^*=\Pi_X$, $J^*J=I$. Put $\Phi=W^{1/2}J$ and $\Psi=W^{-1/2}J$. Then
\[
 W^{1/2}\Pi_XW^{-1/2}=\Phi\Psi^*,\qquad
 \Phi^*\Phi=I+(q-1)K_X,\quad \Psi^*\Psi=I-(1-1/q)K_X.
\]
Both Gram operators are positive definite and commute. Using $\|F\|^2=\|F^*F\|=\|FF^*\|$ twice yields
\[
 \|\Phi\Psi^*\|^2
 =\|\Psi(\Phi^*\Phi)\Psi^*\|
 =\|(\Phi^*\Phi)^{1/2}(\Psi^*\Psi)(\Phi^*\Phi)^{1/2}\|
 =\left\|I+\frac{(q-1)^2}{q}K_X(I-K_X)\right\|.
\]
This proof also holds in infinite dimensions. If $\mathcal B=\{0\}$, the projected centered gradient vanishes. Otherwise $K_X=J^*\Pi_MJ$ is a positive contraction, and $K_X(I-K_X)=I/4-(K_X-I/2)^2\preceq I/4$. The scalar direction is arbitrary, so the resulting matrix bound is in the positive semidefinite order. Upon integrating over contexts, the variance of the common conditional mean is added to both sides, preserving the uniform bound since $(q+1)^2/(4q)\ge1$.

\textbf{Attaining the bound.} For a finite distribution of $(M,X)$, let $f$ be a unit eigenfunction at a maximizing eigenvalue $\lambda$, identified with its inclusion in $L^2_0$. With $h=W^{-1}f$ we have $\Pi_Xh=d f$, $d=1-(1-1/q)\lambda>0$. Hence
\[
 \frac{\langle \Pi_Xh,W\Pi_Xh\rangle}{\langle h,Wh\rangle}
     =\frac{d^2[1+(q-1)\lambda]}{d}
     =1+\frac{(q-1)^2}{q}\lambda(1-\lambda).
\]
The cross term in the norm of $h+\eta(\Pi_Xh-h)$ vanishes since $Wh=f$ belongs to $\mathcal B$. Hence mixing with weight $\eta$ gives ratio $1+\eta^2(C_q-1)$. To realize this $h$ as a gradient up to scale, use a binary logit $\theta$ at $\theta=0$ and $P(Y=1\mid M,X)=1/2-\epsilon h(M,X)$. A sufficiently small $\epsilon>0$ works since the law is finite. For $q>1$, universal contraction for this feature law is therefore equivalent to $K_X^2=K_X$. Equivalently $\Pi_M$ maps functions of $X$ to functions of $X$, since $\|(I-\Pi_X)\Pi_Mf\|^2=\langle f,K_X(I-K_X)f\rangle$ for $f\in\mathcal B$. By self-adjointness, $\mathcal B^\perp$ is then also invariant under $\Pi_M$, which is precisely $\Pi_M\Pi_X=\Pi_X\Pi_M$.

\textbf{Checking the example.} In Example~\ref{ex:reveal}, $\E[X\mid M]=rM$ and $\E[M\mid X]=X$, giving the stated eigenvalue. With $H$ the number of revealed signs, the respective table gradients at $\theta=0$ are
\[
 M(H/q-c),\qquad (1-c)MH/q,\qquad
 \one\{H>0\}M(H/q-c)
\]
for L2, $\point$ and $\joint$. Thus $\joint$ removes $c^2(1-r)^q$ of the variance. In contrast, $\point$ raises it for $0<r<1$, $q>1$. When both variances vanish, Figure~\ref{fig:limits}b shows the limiting ratio.

\section{Proof of Theorem~\ref{th:quota}}\label{app:quota}
\textbf{When is a label forced?} Fix a scalar direction. Write $Z=Q(C)$, $f_i(c)=h_i(c)-\E_Q h_i(Y_i)$ and $v_i=\E_Q f_i(Y_i)^2$. Let $E_i$ be the event that the rows other than $i$ meet all quotas. On $E_i$, every label remains feasible and row $i$ has law $p_i^0$. On $C\setminus E_i$, only its observed class is feasible. Thus $r_i=f_i(Y_i)\one_{E_i}$ under $P$.

Write $K_{ij}=\E_P[r_i r_j]$. The residuals have zero mean, and $\Cov_P(G,r_i)=K_{ii}$ follows by conditioning on the other rows. Since $E_i\subseteq C$ and $Y_i$ is independent of $E_i$ under $Q$,
\begin{equation}\label{eq:diagonal}
 ZK_{ii}=v_iQ(E_i).
\end{equation}
\textbf{When can two residuals be correlated?} For $i\ne j$, let $a_{ijc}$ be the $Q$-probability that after deleting both rows all quotas hold except for a deficit of exactly one in class $c$. If all quotas already hold, the two centered factors have mean product zero. If the total deficit exceeds one, $E_i\cap E_j$ is impossible. Otherwise both rows must have class $c$ for $E_i\cap E_j$ to hold. Therefore
\[
 ZK_{ij}=\sum_c a_{ijc}p_i^0(c)p_j^0(c) f_i(c)f_j(c).
\]
Let $N_{-i,c}$ count class $c$ excluding row $i$. For each class,
\[
 \sum_{j\ne i} a_{ijc}p_j^0(c)
 =\ell_c Q(E_i,N_{-i,c}=\ell_c).
\]
On the event on the right, exactly $\ell_c$ choices of $j$ leave class $c$ one short. Both sides vanish if $\ell_c=0$. Apply $2uv\le u^2+v^2$ to $f_i(c)$ and $f_j(c)$, then extend the nonnegative sums over all other rows to get
\begin{align*}
 2Z\sum_{i<j,\ i,j\in\mathcal A}K_{ij}
 &\le\sum_{i\in\mathcal A,c}p_i^0(c) f_i(c)^2
                  \ell_c Q(E_i,N_{-i,c}=\ell_c)\\
 &\le L\sum_{i\in\mathcal A}v_iQ(E_i)=LZ\sum_{i\in\mathcal A}K_{ii}.
\end{align*}
\textbf{Combining the bounds.} Set $\Delta=\sum_{i\in\mathcal A}r_i$ and $\kappa=\sum_{i\in\mathcal A}K_{ii}$. Then $\Var_P(\Delta)\le(1+L)\kappa$ and $\Cov_P(G,\Delta)=\kappa$. Cauchy--Schwarz gives $\kappa^2\le\Var_P(G)(1+L)\kappa$, whence $\kappa\le(1+L)\Var_P(G)$ also when $\kappa=0$. Substituting in \eqref{eq:resid} yields
\[
 \Var_P(G_\eta)\le\Var_P(G)+[\eta^2(1+L)-2\eta]\kappa.
\]
If the bracket is nonpositive, drop the second term. Otherwise insert the upper bound on $\kappa$. This proves the claim in every direction. We may also choose the subset randomly, independently of the labels given the fixed state, since the conditional means agree.

\textbf{Sharpness.} The example in Section~\ref{sec:quota} gives the ratio $[1-\eta(1+L(1-p))]^2$ for every $p\in(0,1)$. As $p\downarrow0$ this reaches the second term in the maximum. To obtain a ratio of one, also require a zero among the $L+1$ rows. The others determine each row's label, yet the first row has positive variance. Its indicator gives equality for every $\eta$. \hfill$\square$

\paragraph{How much variance can remain under ordinary coverage?}
If all positive quotas equal one, let $\bs R$ be the required classes and $k=|\bs R|$. When $\eta=1$ and we replace all labels, only classes that occur once contribute to the difference from the original mean,
\[
 G_1-\E_QG=\sum_{i:Y_i\in\bs R,\ N_{Y_i}=1}f_i(Y_i).
\]
There are at most $k$ terms. Squaring, applying Cauchy--Schwarz, discarding the other acceptance requirements and using independence gives
\[
 Z\Var_P(G_1)
 \le k\sum_{i=1}^{q}\sum_{c\in\bs R} p_i^0(c)f_i(c)^2\prod_{j\ne i}(1-p_j^0(c))
 \le k e^{1-m}\Var_Q(G),
 \qquad m=\min_{c\in\bs R}\sum_i p_i^0(c).
\]
The last inequality uses $1-x\le e^{-x}$ and $p_i^0(c)\le1$. This compares to variance before selection with the simulator state fixed. Variation across mechanisms and inputs remains.

\section{Experimental details and numerical checks}\label{app:experiments}

\subsection{Discrete generator and training protocol}
We order five binary variables at random. Draw one edge probability uniformly from $[0.2,0.6]$ and include each forward edge independently with that probability. If a node has more than two parents, keep two chosen uniformly. With probability $1/2$ every district is a singleton. Otherwise we choose one or two disjoint confounded pairs with equal probability. A node with $k$ parents has $2^{2^k}$ response types. For each district we draw the probability vector over joint types from a symmetric Dirichlet with a common per-table concentration chosen uniformly from $\{0.25,0.5,1\}$. The target node is uniform, and the feature order is randomized. We compute the 32 cell probabilities by \eqref{eq:push}.

The model normalizes features using only context statistics, with a standard deviation floor of 0.1. Across rows, queries attend only to the context. The small and medium models have 3 and 6 layers, embedding widths of 96 and 192, 4 attention heads each and feedforward widths of 192 and 384. We use 1.28 million training tables with 16 queries each. The context size $N=\lfloor\exp(U)\rfloor$, $U\sim\mathrm{Uniform}[\log 4,\log 65)$, is shared within a batch of 64. Each run uses AdamW with zero weight decay, betas $(0.9,0.999)$, 5\% linear warmup, cosine decay to zero and gradient norm clipping at one. The learning rate grid doubles from $5\cdot10^{-4}$ to $8\cdot10^{-3}$ for the small model, and from $1.25\cdot10^{-4}$ to $2\cdot10^{-3}$ for the medium model. If the best rate lies at an edge, we extend the grid in that direction by one step, at most twice. All optima through 20,000 updates were interior. We tune with seed 0 on 5,000 validation tables and add seeds 1 and 2 with matched tables and initializations across targets. We reserve 15,000 tables for testing, stratifying the split by context size.

\begin{table}[ht]
\centering
\caption{Median test KL across three seeds in $10^{-3}$ nats. The step ratio compares 20,000 hard-label updates with the estimated number of updates needed to match that score for the same model.}\label{tab:steps}
\small
\begin{tabular*}{.94\linewidth}{@{\extracolsep{\fill}}llrrrrr@{}}
\toprule
Model & Target & 2,500 & 5,000 & 10,000 & 20,000 & Step ratio\\
\midrule
S & L0 & 7.56 & 4.30 & 2.75 & 2.23 & 1.00 \\
S & L2 & 6.02 & 3.26 & 3.32 & 1.85 & 1.25 \\
S & L2.5-16 & 3.72 & 2.80 & 2.08 & 1.74 & 2.36 \\
S & L3-fb & 2.68 & 1.86 & 1.34 & 0.92 & 5.67 \\
M & L0 & 5.09 & 3.30 & 2.33 & 1.74 & 1.00 \\
M & L2 & 3.88 & 2.57 & 1.91 & 1.26 & 1.71 \\
M & L2.5-16 & 3.14 & 2.22 & 1.68 & 1.02 & 2.18 \\
M & L3-fb & 2.04 & 1.42 & 0.79 & 0.42 & 5.90 \\
\bottomrule
\end{tabular*}
\end{table}

\paragraph{Estimating the posterior predictive distribution.}
We draw a collection of mechanisms $s$ from the prior. For each query, average $P_s(Y=1\mid X_i)$ with weights $w_s=P_s(X_i)\prod_{(x,y)\in\dataset}P_s(x,y)$ normalized to sum to one. Training uses approximately $1.5\cdot10^6(N/16)^{3.5}$ samples rounded up to chunks of $2^{21}$, with a maximum realized bank of $192{,}937{,}984$ draws. L3-fb switches to L2.5-16 if the effective sample size $(\sum_s w_s)^2/\sum_s w_s^2$ falls below 50. The reference bank uses $10^9$ independent prior draws, with seed 202 versus 101 for training. Test loss averages $\KL(\widehat P_{\rm ref}\|p_i)$ over queries. The reference still has sampling error, especially at large $N$, but it is independent of the training draws. In Table~\ref{tab:steps} we interpolate between the first two consecutive runs that bracket the target on a log--log scale. We never extrapolate.

\subsection{Exact finite-prior experiment}\label{app:finite}
We use earlier small models trained on hard labels for 20,000 steps with schedule-free AdamW at learning rate 0.004. These checkpoints were chosen independently of Table~\ref{tab:steps}. We draw 4,096 mechanisms using NumPy seed 20261211. For each context, we choose a mechanism uniformly with replacement and sample its rows. We then infer which mechanism produced the context by summing over all 4,096 possibilities. This calculation is exact for the finite prior. With many context rows, just a few mechanisms may carry most of the posterior probability.

For context $\dataset$, let $\pi_s\propto P_s(\dataset)$, $d_{sx}=P_s(X=x)$, $u_{sx}=P_s(Y=1\mid X=x)$, and $z_x$ be the logit difference for class 1 versus class 0. With $p_x$ the predicted positive probability, set
\[
 t_x=\frac{\sum_s\pi_s d_{sx}u_{sx}}{\sum_s\pi_s d_{sx}},\qquad
 H_{xx'}=(\nabla_\theta z_x)\T \nabla_\theta z_{x'}.
\]
We use the full network in double precision. For target $t_{sx}'$ equal to $u_{sx}$ or $t_x$, put $v_{sx}=d_{sx}(p_x-t_{sx}')$, $\bar v=\sum_s \pi_s v_s$. The two trace terms of \eqref{eq:two} are
\begin{align*}
 a &=\sum_{s,x}\pi_s d_{sx}(p_x-t_{sx}')^2H_{xx}-\bar v\T H\bar v,\\
 b &=\sum_s\pi_s v_s\T H v_s-\bar v\T H\bar v.
\end{align*}
For L0 use the L2 quantities and add $\sum_{s,x}\pi_s d_{sx}u_{sx}(1-u_{sx})H_{xx}$ to $a$. The conditional covariance trace of the average is $(a+(q-1)b)/q$. All 16 logit derivatives are computed by automatic differentiation. As a check, the last affine layer alone has Gram entries $2(1+f_x\T f_{x'})$ for hidden representations $f_x$. Its trace calculations agreed with the corresponding automatic derivatives throughout the scan.

\begin{table}[ht]
\centering
\caption{Full-gradient scan at $q=16$. We average each target's conditional variance over 1,024 contexts. The last columns count contexts with a $\point$/L2 ratio above $1+10^{-6}$ and give the largest ratio. The threshold excludes numerical ties.}\label{tab:scan}
\small
\begin{tabular*}{.94\linewidth}{@{\extracolsep{\fill}}rrrrrrr@{}}
\toprule
$N$ & Seed & L0 & L2 & $\point$ & Increases & Maximum\\
\midrule
8 & 0 & 1.51562 & 0.98764 & 0.02660 & 0 & 0.6493 \\
8 & 1 & 1.80971 & 1.17391 & 0.03073 & 0 & 0.6261 \\
8 & 2 & 3.96212 & 2.38191 & 0.09895 & 0 & 0.8978 \\
32 & 0 & 0.79944 & 0.15657 & 0.04492 & 2 & 1.0606 \\
32 & 1 & 0.81752 & 0.15911 & 0.04414 & 2 & 1.0496 \\
32 & 2 & 3.44504 & 0.85507 & 0.34861 & 4 & 1.0966 \\
\bottomrule
\end{tabular*}
\end{table}

We first checked only the last layer. The same two contexts of size 32 exceeded the threshold in all three seeds. Figure~\ref{fig:conditional}c shows the larger of those two effects (zero-based index 238). We then computed the full gradients for every context. We checked the bound for a fixed feature distribution separately, using the eigenvalues for nonconstant eigenfunctions of
\[
 D^{-1/2}d\T\operatorname{diag}(\pi)dD^{-1/2},
 \qquad D=\operatorname{diag}(d\T\pi).
\]
This matrix represents the two conditional expectations in $K_X$ after a change of basis. The constant function gives eigenvalue one. The bound covers all label distributions and classifiers, so it can exceed the observed ratio by a wide margin.

\paragraph{Joint posterior on the selected contexts.}
We estimated the variance reduction from L2 to $\joint$ on the two contexts selected using the last layer. For each context we sample $s\sim\pi$ and a vector of counts $n\sim\mathrm{Multinomial}(16,d_s)$. The joint teacher uses the mechanism posterior $\pi'_j\propto\pi_j\prod_x d_{jx}^{n_x}$. Put $r_x=(n_x/16)(u_{sx}-\sum_j\pi'_j u_{jx})$. By \eqref{eq:proj}, $\E[r\T Hr\mid\dataset]$ is the drop in variance. We divide the empirical mean over 65,536 independent draws by the exact L2 trace. For context 238 the percentage reductions were $2.94$, $3.52$ and $4.50$ (Monte Carlo standard errors $0.16$, $0.17$ and $0.19$ percentage points). For context 160 they were $0.032$, $0.036$ and $0.040$ (standard errors $0.010$, $0.011$ and $0.012$). These errors are conditional on the selected contexts, finite prior and weights. We share draws across models. The estimates are separate from Table~\ref{tab:scan}.

\subsection{How we measure gradient variance on native tables}
We use the MLP-SCM generator in TabICL 0.1.3, with up to 20 features and eight classes. For each eligible row, we integrate the Gaussian density over each possible class interval. With rank cutoffs we fix the boundary rows. With value cutoffs we account for changes in the fitted means and scales. The method tries to preserve the other labels, the class set and the first valid split among the initial order and up to ten retries. It keeps hard labels for observed downstream features, rank boundaries and degenerate or inconsistent cases. If this decision depends on the draw itself, the target need not be a conditional expectation. The comparison measures the combined effect of all these choices.

Seeds 4302 and 4303 used the same training tables. We tested learning rates $\{10^{-4},2\cdot10^{-4},4\cdot10^{-4}\}$ for 4,096 steps. The largest gave the best held-out hard-label loss. We use evaluation weights after 48,000 updates, separate from the benchmark runs below.

\paragraph{Gradient measurement.}
We use two sets of 256 independent table pairs. Let $g_i$ be a query gradient and $g=q^{-1}\sum_i g_i$. Assigning independent random signs $\epsilon_i$ with equal probability of $+1$ and $-1$ cancels cross terms on average,
\[
 \E_{\epsilon}\left[q\left\|\frac1q\sum_i\epsilon_i g_i\right\|^2\right]
 =\frac1q\sum_i\|g_i\|^2 .
\]
We average two such estimates per table for the row second moment and use $\|g\|^2$ for the table second moment. Within each pair, average each moment and subtract the inner product of the two table gradients to remove the squared mean. This gives variance traces for a uniform table and a uniform query within it, even when $q$ varies. We do this for each teacher and weight both sets equally before taking ratios. For each of 10,000 bootstrap samples we resample pairs within each fixed half of each set, using the same indices for both models and teachers. Intervals use the 2.5th and 97.5th percentiles at fixed weights.

\paragraph{A shared pool of noise draws.}
In a separate experiment with rank cutoffs, we fix the noise in the context and boundary rows. We redraw the remaining query noise eight times independently from its original distribution. For each draw we repeat the class coding, normalization and split checks. We always include the original. With independent noise draws, every candidate that passes the checks is equally likely to be the original (Theorem~\ref{th:pool} with $m=9$). Of 512 tables, 128 were eligible. Of 1,024 proposals, 1,009 passed. The pool changed targets in 93 tables.

For hard and pooled gradients $G$ and $G_m$, we estimate the drop in variance by averaging $\|G-G_m\|^2$. The 95\% paired bootstrap intervals for the fraction removed were $[0.72,1.95]\%$ and $[0.64,1.77]\%$. Directly subtracting the two separate trace estimates gave $0.94\%$ and $0.73\%$, with respective intervals $[-0.39,2.33]\%$ and $[-0.38,1.86]\%$. On an RTX A5000, we timed 48 blocks of two tables after six warm-up blocks, balancing the order of the three teachers. Timing included generation and one forward and backward pass at fixed weights, excluding optimization and I/O. The paired interval for extra cost was $[1.84,3.14]\%$. For independent tables with per-table cost $c$ and covariance trace $v$, the mean of $B/c$ gradients has trace $cv/B$ ignoring integer rounding. Replacing $c$ by $(1+\rho)c$ and $v$ by $(1-\delta)v$ improves this quantity precisely when $\delta>\rho/(1+\rho)$.

\subsection{Continuous features and transfer evaluation}
The bridge prior hides the four binary features. Each visible feature depends on one hidden variable, unless it is pure noise. For continuous features we draw a Gaussian value, then apply a monotone transformation. The two hidden states have means drawn from $\mathcal N(0,3^2)$ and share a standard deviation drawn log-uniformly on $[0.5,2]$ for each feature. Categorical features have two to five categories with Dirichlet probabilities. The teacher uses the values before transformation. Together with the parameters these determine the stored features and may reveal more than a rounded value. If either class is absent from the context, we redraw the mechanism and table. Given an accepted context this puts no further restriction on query labels.

Training uses 1,000-row tables, one per update, six layers, width 192, six heads, feedforward width 768 and schedule-free AdamW with learning rate $10^{-4}$ and 1,000 warm-up updates. We train for 48,256 updates on identical bridge tables across targets. We evaluate on 5,000 fresh tables per checkpoint, averaging loss first over queries and then over tables. For each seed, we check when each target first matches or beats the final L0 loss, every 3,200 updates and at the end. All targets reached it. The final L2 minus L1 loss differences were $(-36.22,-16.17,67.42)\cdot10^{-6}$ nats. We use these checkpoints without interpolation.

For transfer we train for 96,512 updates from 256,000 tables, all native or split equally between the two priors. We follow the benchmark's subsampling and five stratified folds (seed 11, up to 1,000 rows and 100 features). We pool out-of-fold predictions per task and average ROC AUC across tasks, using one-versus-rest for multiclass problems.

We evaluate over updates 48,256 through 96,512. We chose this window after the native runs. The evaluation schedule changed after threshold crossings, leaving 18, 14 and 32 matched evaluations for the three seeds. For the mixture we fixed the window in advance with 40 matched evaluations per seed. The seed-level changes in units of $10^{-3}$ were $(1.259,1.420,1.129)$ for native rowwise L1, $(-0.730,0.160,-0.092)$ for mixed L2 and $(0.057,2.694,-1.492)$ for mixed L2.5-16. The intervals in Table~\ref{tab:real} use two degrees of freedom. They describe variation across initializations with training and evaluation data fixed.

\subsection{Independent numerical checks of the bounds}
We enumerated 18 finite candidate-pool settings and 36 instances of Example~\ref{ex:reveal} with rational arithmetic, checking both the residual identity and its sharp cases. For 144 combinations of finite feature laws and query counts we independently formed the covariance of cell frequencies and solved the generalized eigenvalue problem on its nonsingular subspace. The result matched \eqref{eq:channel} to within $2\cdot10^{-10}$. To check the quota rule independently, we grouped accepted tables by all labels except the one being predicted. Across 3,872 combinations of row subsets, weights and quotas with two or three classes, the largest eigenvalue of covariance minus its bound was below $10^{-11}$. We also checked the exact binary variance ratio with rational arithmetic for $L=1,\ldots,5$. These tests complement the analytic proofs.

\end{document}